\documentclass[10pt,letterpaper,twocolumn]{article}
\usepackage[letterpaper,left=0.76in,right=0.76in,top=0.78in,bottom=0.88in,footskip=28pt]{geometry}
\usepackage[T1]{fontenc}
\usepackage{newtxtext}
\usepackage{amsmath}
\usepackage{newtxmath}
\usepackage{microtype}
\usepackage{graphicx,booktabs}
\usepackage{cite,xurl}
\usepackage{balance,needspace}
\makeatletter
\renewcommand{\subsection}{\@startsection{subsection}{2}{0pt}%
  {-3.0ex plus -1ex minus -.2ex}{1.3ex plus .2ex}%
  {\normalfont\fontsize{11}{13}\selectfont\bfseries\raggedright\hyphenpenalty=10000}}
\makeatother
\usepackage[font=small,labelfont=bf,labelsep=period,skip=5pt]{caption}
\usepackage{xcolor}
\definecolor{crossref}{RGB}{24,74,120}
\usepackage{hyperref}
\hypersetup{
  pdftitle={DSCE-Net: Dual Spatial Contrast Encoding for Camera--LiDAR Off-Road Segmentation},
  pdfauthor={Yi Liu, Delin Qu, Taofei Jiang, Jing Jin, Jie Liu},
  pdflang={en-US},
  colorlinks=true,allcolors=crossref,
  bookmarksnumbered=true,bookmarksopen=true,bookmarksopenlevel=1
}
\usepackage{bookmark}
\newcommand{\dsce}{\textbf{DSCE-Net}}
\newcommand{\tremark}[1]{\par\smallskip\begin{minipage}{\linewidth}\footnotesize #1\end{minipage}}
\title{DSCE-Net: Dual Spatial Contrast Encoding for Camera--LiDAR Off-Road Segmentation}
\author{Yi Liu\textsuperscript{1,*}\qquad Delin Qu\textsuperscript{2}\qquad Taofei Jiang\textsuperscript{1}\qquad Jing Jin\textsuperscript{1,2}\qquad Jie Liu\textsuperscript{1,3}\\[4pt]
  \small\textsuperscript{1}Zhengzhou Advanced Research Institute of Harbin Institute of Technology, Zhengzhou, China\\
\small\textsuperscript{2}Department of Control Science and Engineering, Harbin Institute of Technology, Harbin, China\\
\small\textsuperscript{3}Institute of Artificial Intelligence, Harbin Institute of Technology, Harbin, China\\[2pt]
  \small\textsuperscript{*}Corresponding author\enspace\href{mailto:liuyi@hitzri.cn}{liuyi@hitzri.cn}}
\date{}
\makeatletter
\renewcommand{\@maketitle}{%
  \begin{center}
    {\fontsize{19}{22}\selectfont\bfseries\@title\par}
    \vskip 13pt
    {\large\begin{tabular}[t]{@{}c@{}}\@author\end{tabular}\par}
  \end{center}
  \vskip 1pt
  \hrule height 0.45pt
  \vskip 9pt
}
\makeatother
\makeatletter
\newcommand{\setbibauthors}{\if@filesw\immediate\write\@auxout{\string\citation{DSCEauthors}}\fi}
\makeatother
\begin{document}
\setbibauthors
\maketitle
\begin{abstract}
In off-road segmentation, different spatial patterns in camera and LiDAR predictions can produce similar local contrast after fusion, obscuring boundary cues. Our Dual Spatial Contrast Encoding Network (DSCE-Net) measures both fused contrast and modality contrast, the local contrast in the signed difference between branch responses. A paired projection preserves fused contrast in the sum of two components and a learned fraction of modality contrast in their difference. Separate normalization makes their relative scales sensitive to how the two contrasts align spatially. Across five seeds, mean road and boundary intersection over union (IoU) reached 88.363\% and 29.157\% on held-out ORAD-3D days. Retrospective transfer to Finnish winter roads yielded 83.245\% and 24.932\%. Boundary IoU averaged 32.930\% on A2D2, 18.878\% on KITTI Road and 32.935\% on a KITTI semantic subset. We found that local changes in the response difference can mark road boundaries. DSCE-Net retains this cue even when fused contrast is weak. Code is available at \url{https://github.com/61a/DSCE-Net}.
\end{abstract}
\section{Introduction}
\begin{figure*}[!t]
\centering
\includegraphics[width=0.92\linewidth]{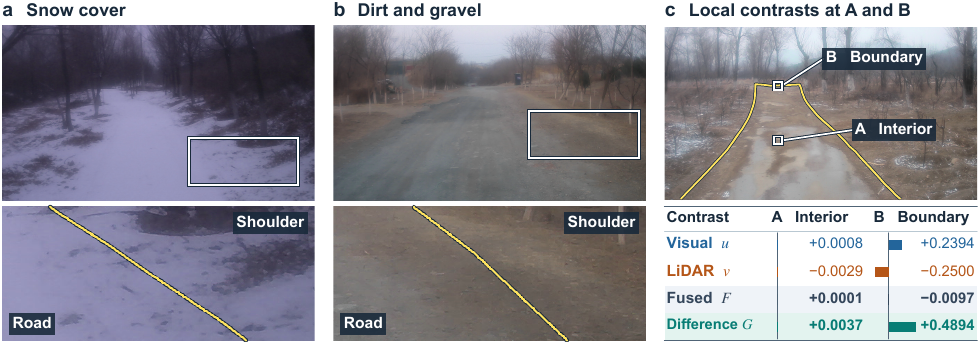}
\caption{ORAD-3D road boundaries. (a,b) White boxes mark enlarged regions and yellow lines trace annotations. (c) Contrasts at A and B share a scale. $G=u-v$ is the difference between visual and LiDAR contrasts. Among interior blocks in this frame with at least 512 valid pixels, 10--90\% road coverage and $|F|<0.01$, B maximized $|G|$.}
\label{fig:obs}
\end{figure*}

Snow or gravel can make an unpaved road and its shoulder look alike (Fig.~\ref{fig:obs}a,b)~\cite{orad,winterauto}. LiDAR can reveal elevation changes~\cite{plard}, but both sensors may offer few clues where height and slope vary little. In a two-branch network, the visual branch processes camera images and the LiDAR branch processes point clouds. Which boundary cues from each branch survive fusion?

Consider adding the two prediction scores (logits) before applying a sigmoid. The same increase in their sum can result from two rising scores or one rising more than the other falls. In Fig.~\ref{fig:obs}c, we average deviations from overlapping window means to measure local contrast. Fused contrast is near zero both inside the road (A) and at the boundary (B). Both branch contrasts are small at A, but at B the visual contrast is strongly positive and the LiDAR contrast strongly negative.

Gating~\cite{sagate} and feature rectification in CMX~\cite{cmx} regulate how color and geometric features interact. For road segmentation, CSFNet-2~\cite{qashqai2026csf} weights features by agreement, Evi-RoadSeg~\cite{xue2025evi} combines image and surface normal evidence, and CFH-Net~\cite{yang2025cfh} rectifies features across scales. Which signals should we encode to distinguish A from B after fusion?

Difference convolutions capture local changes in face anti-spoofing~\cite{central} and edge detection~\cite{pixel}. In RGB-D segmentation, pixel differences guide feature extraction or attention~\cite{rgbd,dcanet}, and DFormerv2~\cite{dformer} uses relative depth in self-attention. Other methods separate shared and modality-specific features~\cite{common} or pool cross-modal differences to recalibrate channels~\cite{imbalance}. Yet no spatial operator on the fused response alone can distinguish branch patterns that produce identical fused responses everywhere.

Even a large difference between branch responses cannot locate an edge if it is constant across the image. At B, however, the signed difference between branch responses varies sharply across the neighborhood. Our Dual Spatial Contrast Encoding Network (DSCE-Net) measures the local contrast of this difference (modality contrast) and of the fused response (fused contrast) over matching subregions. Modality contrast distinguishes A from B even when fused contrast is weak. It also captures unequal changes in the same direction.

We solve a constrained least-squares problem to obtain a paired projection whose outputs sum to the fused contrast and differ by a learned fraction of the modality contrast. Even at zero fused contrast, the two outputs can carry a boundary cue. Projecting before group normalization (GN) lets the spatial alignment of the two cues affect the relative scales of the outputs. We prove that no fixed affine convolution of separately normalized contrasts can reproduce both normalized components for all inputs.

\section{Dual spatial contrast encoding}
\begin{figure*}[!t]
\centering
\includegraphics[width=\linewidth]{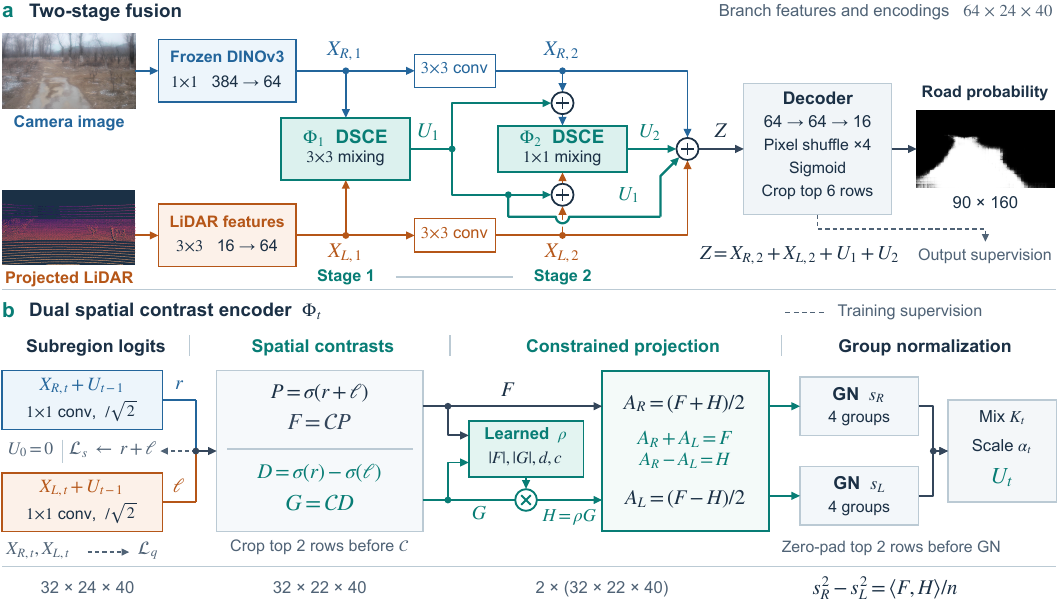}
\caption{DSCE-Net. (a) We add $U_1$ to each branch before the second encoding and pass it directly to the decoder. (b) The projected components sum to $F$ and differ by $H=\rho G$. Each component has one normalization group per quadrant. Dashed paths indicate training supervision.}
\label{fig:net}
\end{figure*}

DSCE-Net encodes fused and modality contrasts in two stages, each with its own adaptive paired projection (Fig.~\ref{fig:net}). We add the first encoding to both branches so that the second stage recomputes the contrasts from features that combine visual and LiDAR cues.
\subsection{Two-stage fusion over corresponding subregions}
We repeat the top row to pad $360\times640$ images to $384\times640$. A frozen DINOv3 backbone (ViT-S/16)~\cite{dino} yields $384\times24\times40$ features. LiDAR inputs include 12 projected descriptors, point cloud elevation, and three class probabilities predicted by a frozen bird's-eye view mapper~\cite{ame}. The visual and LiDAR branches use $1\times1$ and $3\times3$ convolutions, respectively, to produce $64\times24\times40$ features. Each then applies a $3\times3$ convolution.

Given visual and LiDAR features $X_{R,t},X_{L,t}$ and encoder $\Phi_t$ at stage $t$, we add $U_1=\Phi_1(X_{R,1},X_{L,1})$ to both branches,
\begin{equation}
U_2=\Phi_2(X_{R,2}+U_1,X_{L,2}+U_1).
\label{eq:u}
\end{equation}
The decoder input is
\begin{equation}
Z=X_{R,2}+X_{L,2}+U_1+U_2.
\label{eq:z}
\end{equation}
Thus $U_1$ contributes both directly and through $U_2$.

\begin{figure}[!tb]
\centering
\includegraphics[width=\linewidth]{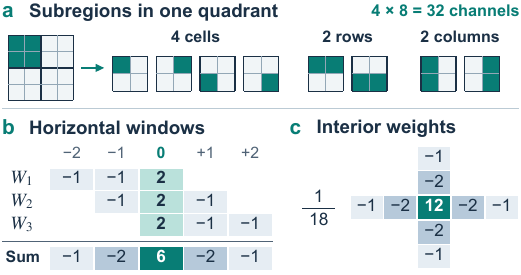}
\caption{(a) Each of four quadrants contributes eight channels. (b) Three horizontal windows cover an interior location. (c) Combining both axes gives the weights in (\ref{eq:c}), including the factor $1/18$. Blank cells have zero weight.}
\label{fig:windows}
\end{figure}

\subsection{Two contrasts on a common spatial support}
Each feature location covers a $4\times4$ output block with eight subregions per quadrant (four cells, two rows, two columns, Fig.~\ref{fig:windows}a). A bias-free $1\times1$ projection yields $4\times8=32$ channels per branch, one per subregion. We supervise the sum of the two $32\times24\times40$ logit tensors.

For each subregion at $i$, the sigmoid $\sigma$ maps visual and LiDAR logits $r_i,\ell_i$ (scaled by $1/\sqrt{2}$) to branch responses. The fused response $P$ and signed difference $D$ are
\begin{equation}
P_i=\sigma(r_i+\ell_i),\qquad D_i=\sigma(r_i)-\sigma(\ell_i).
\label{eq:p}
\end{equation}
The logit sum cannot determine $D$. For $\ell=-r$, $P=0.5$ everywhere but $D=2\sigma(r)-1$ can vary across a boundary.

After cropping the top two rows, let $\mathcal W_i$ contain all complete horizontal and vertical three-cell windows covering $i$ on the $22\times40$ grid. With $\bar z_W$ the window mean, define
\begin{equation}
(\mathcal C z)_i=\frac{1}{6}\sum_{W\in\mathcal W_i}(z_i-\bar z_W).
\label{eq:c}
\end{equation}
Six windows cover interior cells at least two cells from each edge and two cover a corner (Fig.~\ref{fig:windows}b,c). Dividing by six everywhere preserves each window's zero sum of deviations. Thus $F=\mathcal C P$ and $G=\mathcal C D$ have zero spatial mean and shape $32\times22\times40$.

The interior stencil cancels affine ramps. Across the full grid, expanding $z_i=\bar z_W+(z_i-\bar z_W)$ in each window and using $\sum_{i\in W}(z_i-\bar z_W)=0$ gives
\begin{equation}
6\langle z,\mathcal C z\rangle
=\sum_W\sum_{i\in W}(z_i-\bar z_W)^2.
\label{eq:energy}
\end{equation}
If $\mathcal C z=0$, every deviation vanishes. Overlapping windows connect the grid, so $z$ is constant. Thus $G$ determines $D$ up to a constant per channel before normalization.

\subsection{Paired projection with a sum constraint}
By linearity, the branch contrasts $u=\mathcal C\sigma(r)$ and $v=\mathcal C\sigma(\ell)$ satisfy $u-v=G$. Their sum generally differs from $F$ because the sigmoid follows logit addition. We seek a pair close to $(u,v)$ with sum $F$, penalizing separation with weight $\lambda\geq 0$,
\begin{equation}
\min_{a+b=F}\ (a-u)^2+(b-v)^2+\lambda(a-b)^2.
\label{eq:min}
\end{equation}
Setting $h=a-b$ reduces the objective to $\tfrac12(h-G)^2+\lambda h^2$ up to an additive constant. The unique solution is
\begin{equation}
A_R=\tfrac12(F+H),\quad A_L=\tfrac12(F-H),\quad H=\rho G,
\label{eq:a}
\end{equation}
where $\rho=(1+2\lambda)^{-1}$ controls retention. For $A=(A_R,A_L)$ with two $32\times22\times40$ components, differences $\Delta$ between locations satisfy
\begin{equation}
\lVert\Delta A\rVert_2^2=\tfrac12\lVert\Delta F\rVert_2^2+
\tfrac12\lVert\Delta H\rVert_2^2.
\label{eq:dist}
\end{equation}
Unequal $H$ thus separates locations with equal $F$. In the fixed model ($\lambda=0,\rho=1,H=G$), the second-stage channel pair in Fig.~\ref{fig:obs}c (seed 1701) gives an A-to-B distance of 0.3435 before GN versus 0.0069 for an equal split of $F$ (see Fig.~\ref{fig:pair} in the supplementary material).

DSCE-Net learns $\rho$ directly from local contrast magnitudes and agreement while preserving $A_R+A_L=F$. We use $f=|F|$, $g=|G|$, relative strength $d=(g-f)/(f+g+10^{-3})$ and signed agreement $c=2FG/(f^2+g^2+10^{-5})$. For $x=(1,\log(1+32f),\log(1+32g),d,c)^\top$, the retention coefficient is
\begin{equation}
\rho=\sigma(\log 9+\theta^\top x).
\label{eq:gate}
\end{equation}
Each stage shares one five-parameter vector per subregion type across quadrants. Setting all 80 parameters to zero initializes $\rho=0.9$.

\begin{table*}[!t]
\caption{Road segmentation accuracy over three seeds and full-network complexity. Bold entries mark the highest mean in each accuracy column.\label{tab:perf}}
\centering\footnotesize
\setlength{\tabcolsep}{3pt}
\begin{tabular*}{\textwidth}{@{\extracolsep{\fill}}lrrrrrrrrr@{}}
\toprule
&\multicolumn{3}{c}{ORAD-3D cross-day (\%)} &\multicolumn{3}{c}{Finnish winter (\%)} &\multicolumn{3}{c}{Full network}\\
\cmidrule(lr){2-4}\cmidrule(lr){5-7}\cmidrule(l){8-10}
Network & Road IoU & mIoU & B-IoU & Road IoU & mIoU & B-IoU & Parameters & GMACs & GFLOPs\\
\midrule
Evi-RoadSeg (2025)~\cite{xue2025evi} & 87.164 & 90.545 & 24.322 & 65.119 & 74.042 & 10.595 & 30,738,444 & 19.988 & 39.9769 \\
CSFNet-2 (2026)~\cite{qashqai2026csf} & 85.632 & 89.376 & 23.654 & 51.098 & 63.213 & 8.771 & 19,361,332 & 9.812 & 19.6238 \\
CFH-Net* (2025)~\cite{yang2025cfh} & 87.895 & 91.032 & 28.221 & 45.347 & 60.037 & 9.802 & 39,510,154 & 36.934 & 73.8676 \\
\midrule
DINOv3 image-only~\cite{dino} & 88.052 & 91.150 & 27.541 & 81.379 & 84.492 & 19.845 & 21,668,176 & 29.420 & 58.8393 \\
\dsce{} & \textbf{88.276} & \textbf{91.319} & \textbf{28.895} & \textbf{84.291} & \textbf{87.186} & \textbf{25.734} & 21,800,435 & 29.529 & 59.0580 \\
\bottomrule
\end{tabular*}
\tremark{IoU denotes intersection over union, mIoU its two-class mean and B-IoU boundary IoU. CFH-Net* is our implementation. The last two networks share frozen DINOv3 features but differ in inputs and heads. Counts include all encoders at $384\times640$. GMACs and GFLOPs denote billions of multiply--accumulates and floating-point operations (two per multiply--accumulate). FLOPs exclude preprocessing, pooling, normalization, reductions and elementwise operations.}
\end{table*}

\subsection{Contrast interaction through group normalization}
Concatenating $A_R,A_L$ and padding two zero rows on top gives $T_t$ of size $64\times24\times40$. Nonaffine GN~\cite{gn} groups channels by component and quadrant (eight groups of eight). We then mix channels with kernel $K_t$ and rescale them by $\alpha_t$,
\begin{equation}
U_t=\alpha_t\odot[K_t\ast\mathrm{GN}_8(T_t)].
\label{eq:gn}
\end{equation}
Let $s_R,s_L$ be the GN denominators and $\widetilde H$ denote $H$ centered over all $n$ group entries including padding. Since $F$ has zero mean,
\begin{equation}
s_R^2-s_L^2=\frac{\lVert F+\widetilde H\rVert^2-\lVert F-\widetilde H\rVert^2}{4n}
=\frac{\langle F,\rho G\rangle}{n}.
\label{eq:n}
\end{equation}
The scales thus depend on spatial and channel alignment. \emph{Proposition.} For this GN ($\epsilon=10^{-5}$) and $0<\rho\leq1$, no fixed affine convolution of separately normalized $F$ and $G$ yields both normalized components for all logits. Take $(q,0),(0,q),(q/2,q/2)$ with common $F\ne0$ and $G=F,-F,0$. Oddness of GN makes the third representation the midpoint of the others under separate GN and any affine map. In a nonzero group set $z=F/2$. At either endpoint the centered components are $z\pm h$, with $h=\widetilde{\rho z}$ and $a=\langle h,z\rangle/\lVert z\rVert^2\in(0,1]$. Since $\lVert z\pm h\rVert\ge(1\pm a)\lVert z\rVert$, after GN their projections onto $z$ have coefficients at most $\phi(1\pm a)$, where $\phi(t)=t/\sqrt{t^2\lVert z\rVert^2/n+\epsilon}$. Strict concavity on $[0,\infty)$ puts their sum below $2\phi(1)$, the third input's value, violating the midpoint relation.

We use $3\times3$ then $1\times1$ mixing kernels. Two pointwise convolutions separated by a Gaussian error linear unit map $Z$ to 64 then 16 channels. Pixel shuffle~\cite{subpixel} gives $96\times160$ logits. Applying the sigmoid and cropping six top rows leaves $90\times160$ cells for training and evaluation.

\begin{table*}[!t]
\caption{Contrast encoding with DINOv3. Tables~\ref{tab:abl} and~\ref{tab:transfer} report means over the same five seeds, including the three in Table~\ref{tab:perf}.\label{tab:abl}}
\centering\footnotesize
\setlength{\tabcolsep}{2pt}
\begin{tabular*}{\textwidth}{@{\extracolsep{\fill}}llrrrrrrr@{}}
\toprule
& & &\multicolumn{3}{c}{ORAD-3D cross-day (\%)} &\multicolumn{3}{c}{Finnish winter (\%)}\\
\cmidrule(lr){4-6}\cmidrule(l){7-9}
Encoding or baseline & Input to GN & Head parameters & Road IoU & mIoU & B-IoU & Road IoU & mIoU & B-IoU\\
\midrule
DINOv3 image-only & --- & 67,024 & 87.992 & 91.100 & 27.474 & 81.577 & 84.673 & 20.603\\
\midrule
Fused contrast alone & $(F/2,F/2)$ & 163,808 & 88.402 & 91.412 & 29.163 & 82.632 & 85.657 & 23.703\\
Separate GN for $F$ and $G$ & $(F,G)$ & 163,808 & 88.235 & 91.290 & 28.734 & 81.854 & 84.948 & 22.922\\
\midrule
Trainable matrix (paired init.) & $W(F,G)^\top$ & 163,816 & 88.251 & 91.301 & 28.889 & 82.429 & 85.484 & 23.746\\
Shared scale & $(A_R,A_L)$, $H=G$ & 163,808 & 88.329 & 91.355 & 29.214 & 82.577 & 85.609 & 23.376\\
\midrule
DSCE-Net (fixed) & $(A_R,A_L)$, $H=G$ & 163,808 & 88.252 & 91.301 & 28.875 & 82.935 & 85.959 & 24.674\\
\dsce{} & $(A_R,A_L)$, $H=\rho G$ & 163,888 & 88.363 & 91.386 & 29.157 & 83.245 & 86.214 & 24.932\\
\bottomrule\end{tabular*}
\tremark{Dual-stream heads shared inputs, decoder design, minibatches and initialization of common weights. The $F$-only model uses both sensors. Separate GN normalizes $F$ and $G$ independently. Within quadrants, shared scale normalizes both components jointly. Both DSCE-Net variants normalize them separately.}
\end{table*}

\begin{figure*}[t]
\centering
\includegraphics[width=0.86\linewidth]{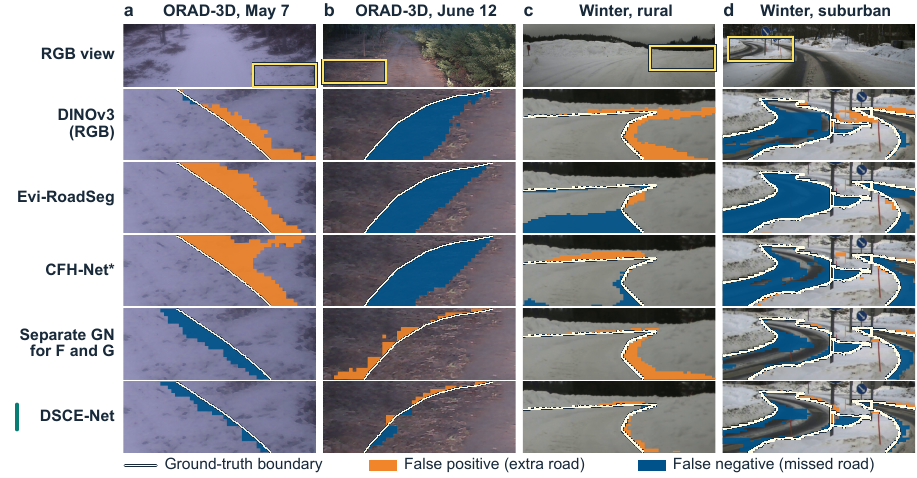}
\caption{ORAD-3D (a,b) and Finnish winter roads (c,d), seed 1701. Crops enlarge the yellow boxes. Light contours trace road labels. Orange and blue mark false positives and false negatives, respectively. Correct predictions remain unshaded.}
\label{fig:cases}
\end{figure*}
\subsection{Road coverage supervision at boundaries}
For each $8\times8$ source cell we divide road and valid pixel counts by 64 to obtain $y_S,w_S$. We sum them for rows and columns and average them for quadrants. For logits $z_S$ we use
\begin{equation}
\mathcal B(z)=\frac{\sum_S[w_S\log(1+\exp(z_S))-y_S z_S]}{\sum_S w_S}.
\label{eq:bce}
\end{equation}
Averaging $\mathcal B(r+\ell)$ over stages for cells, rows and columns gives $\mathcal L_s$. The mean quadrant loss $\mathcal L_q$ covers both branches at both stages, before adding $U_1$ at stage two. For output logits $z$, we minimize
\begin{equation}
\mathcal L=\mathcal B(z)+0.5\mathcal L_{\rm Dice}+0.25\mathcal L_q+0.25\mathcal L_s.
\label{eq:loss}
\end{equation}
The source masks also define the soft Dice loss~\cite{dice}, $\mathcal L_{\rm Dice}=1-(2\sum_i p_i y_i+1)/(\sum_i(p_iw_i+y_i)+1)$ with $p_i=\sigma(z_i)$.

\section{Experiments}
Boundary shifts can alter road width with little effect on mask overlap, so we evaluate both regions and boundaries.
\subsection{Datasets and evaluation protocol}
We assigned the 12 ORAD-3D days~\cite{orad} cyclically to three folds in chronological order. Per seed, we trained one model per held-out fold and a fourth on all 1,663 frames. We applied the latter without weight updates to the Finnish Winter Driving Dataset~\cite{winter} (800 test and 200 validation frames), the Audi Autonomous Driving Dataset (A2D2)~\cite{a2d2} (1,008 frames), KITTI Road (289 images) and a KITTI semantic subset (32 frames)~\cite{kitti,kittieval,city}. We had access to results on these datasets while designing the network, so the transfer comparisons are retrospective.

\begin{table*}[t]
\caption{Transfer from ORAD-3D without weight updates for the models in Table~\ref{tab:abl} and two controls. KITTI Road uses image-plane evaluation. The semantic subset covers distinct locations. The $2\times2$ matrices mix contrasts within pairs. The $1\times1$ convolution also mixes channels.\label{tab:transfer}}
\centering\footnotesize\renewcommand{\arraystretch}{1.08}
\setlength{\tabcolsep}{2pt}
\begin{tabular*}{\textwidth}{@{\extracolsep{\fill}}lrrrrrrrrr@{}}
\toprule
&\multicolumn{3}{c}{A2D2 (\%)} & \multicolumn{3}{c}{KITTI Road (\%)} & \multicolumn{3}{c}{KITTI semantic subset (\%)}\\
\cmidrule(lr){2-4}\cmidrule(lr){5-7}\cmidrule(l){8-10}
Encoding or baseline & Road IoU & mIoU & B-IoU & Road IoU & mIoU & B-IoU & Road IoU & mIoU & B-IoU\\
\midrule
DINOv3 image-only & 85.077 & 88.287 & 29.405 & 70.774 & 80.941 & 18.795 & 84.014 & 89.490 & 31.490 \\
Fused contrast alone & 85.763 & 88.797 & 32.673 & 69.722 & 80.164 & 18.701 & 84.344 & 89.674 & 32.375 \\
Separate GN for $F$ and $G$ & 85.950 & 88.955 & 32.240 & 71.018 & 81.091 & 19.652 & 84.858 & 90.018 & 32.383 \\
Trainable $2\times2$ (identity init.) & 86.062 & 89.049 & 32.711 & 70.773 & 80.918 & 19.777 & 84.695 & 89.913 & 32.316 \\
Trainable $2\times2$ (paired init.) & 85.831 & 88.850 & 31.818 & 69.852 & 80.254 & 18.750 & 84.421 & 89.716 & 32.391 \\
Trainable $1\times1$ convolution & 85.797 & 88.853 & 31.091 & 71.163 & 81.199 & 19.295 & 83.979 & 89.433 & 29.579 \\
Shared scale & 85.922 & 88.948 & 31.729 & 71.507 & 81.442 & 20.254 & 83.881 & 89.397 & 31.400 \\
\midrule
DSCE-Net (fixed) & 85.950 & 88.967 & 32.372 & 70.072 & 80.416 & 18.899 & 82.946 & 88.716 & 30.015 \\
\dsce{} & 86.314 & 89.238 & 32.930 & 70.025 & 80.373 & 18.878 & 84.749 & 89.938 & 32.935 \\
\bottomrule
\end{tabular*}
\end{table*}
We trained for 30 epochs with AdamW~\cite{adamw} (batch size 16, weight decay 0.01, no augmentation), resetting optimizer state after epoch 16. Each cosine schedule ended at one tenth of its starting rate (0.002 then 0.0008 for DINOv3 heads). At threshold 0.5 we measured road IoU and mIoU at native resolution. B-IoU~\cite{boundary} compares two-cell inner bands on the prediction grid (Chebyshev distance, majority labels, ties and unlabeled cells excluded). We pooled counts per day, winter split or other dataset, weighted days or splits and seeds equally and computed differences before rounding. Paired 95\% percentile intervals used 10,000 bootstrap draws of ORAD-3D days with seeds fixed or all 50,000 joint resamples of five seeds and two sequences per winter split. Figure~\ref{fig:paired} in the supplementary material shows the paired B-IoU intervals.

\subsection{Road segmentation across networks}
With the frozen DINOv3 backbone, adding LiDAR and replacing the image-only head increased parameters by 0.61\% and FLOPs by 0.37\% (Table~\ref{tab:perf}). DSCE-Net scored 1.354 B-IoU points higher on ORAD-3D ($[0.601,2.167]$). On Finnish winter roads it gained 2.91 points in road IoU and 5.89 in B-IoU.

The other networks used different encoders and LiDAR-derived normals. ORAD-3D B-IoU was 28.895\% for DSCE-Net, 24.322\% for Evi-RoadSeg and 23.654\% for CSFNet-2. DSCE-Net used 45\% fewer parameters and 20\% fewer FLOPs than CFH-Net*. The interval for their 0.67-point B-IoU difference included zero. We next held the backbone and inputs fixed.

\subsection{Effect of constrained contrast encoding}
With both sensors, DSCE-Net scored 0.006 B-IoU points below the model trained with $F$ alone on ORAD-3D and 1.229 above it in winter (Table~\ref{tab:abl}). Both intervals included zero. To test whether the fixed-projection model uses $G$ at inference, we removed it from both stages, leaving $(F/2,F/2)$ before GN. With weights unchanged, five-seed B-IoU fell from 28.875\% to 24.829\% on ORAD-3D, 24.674\% to 22.137\% in winter and 30.015\% to 23.922\% on the KITTI semantic subset.

We initialized a trainable $2\times2$ matrix per stage to the fixed projection, allowing both sum and difference to change. Fixed projection and DSCE-Net outperformed this control in winter B-IoU for all five seeds, averaging 0.928 and 1.187 points higher ($[0.085,2.151]$ and $[0.018,2.433]$). Differences on ORAD-3D were $-0.014$ and $+0.268$ points. DSCE-Net averaged higher road IoU and B-IoU than this control in all five settings (Tables~\ref{tab:abl} and~\ref{tab:transfer}).

Separate GN of $F$ and $G$ omits the cross term in (\ref{eq:n}). Against this baseline, DSCE-Net gained 0.13 road IoU and 0.42 B-IoU points on ORAD-3D and 1.39 and 2.01 in winter. The B-IoU intervals were $[0.046,0.925]$ and $[0.408,4.682]$. DSCE-Net recovered more road in Fig.~\ref{fig:cases}a and misclassified less of the shoulder in (b,c). Both models missed part of the bend in (d).

On A2D2, DSCE-Net led on all three metrics, with B-IoU 0.69 points above separate GN. On the KITTI semantic subset, B-IoU was 0.55 points higher despite slightly lower road IoU. On KITTI Road, DSCE-Net achieved 70.025\% road IoU and 18.878\% B-IoU. Both scores were close to those of the fixed variant, though B-IoU was 0.77 points below separate GN. The shared-scale variant led on all three metrics, with 71.507\% road IoU and 20.254\% B-IoU.

Learning $\rho$ from 0.9 instead of fixing $\rho=1$ gave higher mean B-IoU in four of five settings. Gains averaged 0.282 points on ORAD-3D (higher for all five seeds, $[0.057,0.526]$) and 0.258 in winter (higher for two, $[-0.336,0.903]$). Replacing $\rho$ with its spatial mean per channel and frame at inference changed winter B-IoU from 24.932\% to 24.966\%.

\begin{figure}[!t]
\centering
\includegraphics[width=\linewidth]{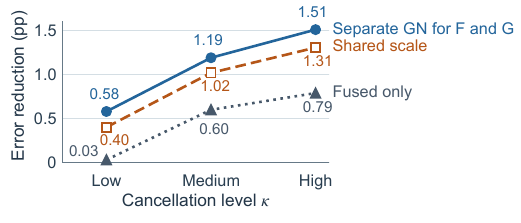}
\caption{Reduction in winter boundary-band pixel error with fixed projection. Curves show each control's error rate minus that of fixed projection in percentage points (pp), averaged over two splits and five seeds. \emph{Fused only} uses $F$ alone. \emph{Shared scale} normalizes both projected components jointly.}
\label{fig:cancel}
\end{figure}

\subsection{Boundary errors under opposing branch contrasts}
The cross term in (\ref{eq:n}) has opposite signs in the two variances and cancels under a shared scale. We fixed $\rho=1$ for both GN groupings during training and evaluation and stratified blocks by cancellation between branch contrasts,
\begin{equation}
\kappa=\frac{\sum (|u|+|v|-|u+v|)}{\sum (|u|+|v|)+10^{-12}}.
\label{eq:kappa}
\end{equation}
Cancellation in $u+v$ determines neither the magnitudes of $F,G$ nor the inner product in (\ref{eq:n}). We pooled 32 first-stage channel pairs per encoding ($F$ alone, separate GN, fixed projection) for each of the first three seeds. Tertiles of out-of-fold ORAD-3D blocks defined common strata without labels. We counted pixel errors at native resolution within two output cells on either side of the labeled boundary.

In winter, separate scales reduced pixel error relative to a shared scale by 0.40, 1.02 and 1.31 points from low to high cancellation (Fig.~\ref{fig:cancel}). The gap widened with cancellation for all five seeds. With equal class weights, it was 0.675 points wider at high than at low cancellation (joint resampling interval $[0.079,0.994]$). In the highest stratum (36\% of the band), the false positive rate fell by 5.05 points and the false negative rate rose by 2.73.

Relative to separate GN of $F$ and $G$, fixed projection reduced pixel error in the highest stratum by 1.51 points in winter and 0.16 on ORAD-3D. We ranked scores within each winter sequence's boundary band, weighting cells by road and background pixel counts. The area under the receiver operating characteristic curve rose from 76.209\% to 77.143\% and average precision from 71.802\% to 73.046\%. Both rose on all four sequences after averaging over seeds.

\section{Conclusion}
We studied how to preserve boundary cues during camera--LiDAR fusion. DSCE-Net uses spatial changes in the signed response difference to distinguish patterns that fused contrast alone can obscure.

Across five settings, DSCE-Net achieved higher mean road and boundary IoU than a model with an unconstrained matrix initialized to the fixed projection. With projection fixed, separate scales reduced winter boundary errors most where branch contrasts canceled strongly, whereas a shared scale gave higher B-IoU on KITTI Road. The results favor preserving local changes in branch disagreement as a boundary cue, with normalization chosen for the setting.

\section*{Acknowledgments}
\addcontentsline{toc}{section}{Acknowledgments}
We gratefully acknowledge financial support from the National Natural Science Foundation of China (Grant Nos. 12603155, 12373107, and 11973021) and the China Postdoctoral Science Foundation (Grant No. 2026M793502).

\clearpage
\balance
\begingroup
\fontsize{9.5}{11.5}\selectfont
\renewcommand{\refname}{References}
\phantomsection
\addcontentsline{toc}{section}{References}
\bibliographystyle{IEEEtran}
\bibliography{refs}
\endgroup

\clearpage
\nobalance
\linespread{1.00}\selectfont
\appendix
\setcounter{figure}{0}
\setcounter{table}{0}
\numberwithin{equation}{section}
\renewcommand{\thefigure}{S\arabic{figure}}
\renewcommand{\thetable}{S\arabic{table}}
\renewcommand{\theequation}{\Alph{section}\arabic{equation}}
\renewcommand{\theHfigure}{supp.\arabic{figure}}
\renewcommand{\theHtable}{supp.\arabic{table}}
\renewcommand{\theHequation}{supp.\Alph{section}.\arabic{equation}}
\twocolumn[{%
  \pdfbookmark[0]{Supplementary Material}{supplement}
  \begin{center}
    {\LARGE\bfseries Supplementary Material\par}
    \vspace{5pt}
    {\large DSCE-Net: Dual Spatial Contrast Encoding for Camera--LiDAR Off-Road Segmentation\par}
  \end{center}
  \vspace{6pt}
}]
\section{Spatial contrast and normalization}
\subsection{Local contrast at an annotated road boundary}
Figure~1c in the main paper and Fig.~\ref{fig:pair} below show the same two blocks in ORAD-3D frame 1619785799042 (held out in fold 0). The fused response rises across the boundary, yet its local contrast is weak both at the boundary (B) and inside the road (A). We traced a pair of learned second-stage responses along column 14 of the fixed-projection model (seed 1701, 30 epochs). Both branches received $U_1$ before subregion projection. With zero-based indexing, cropped cell $(i,j)$ starts at image pixel $(32j,16+32i)$. The snow and gravel scenes in Fig.~1a,b are ORAD-3D frames 1620323298178 and 1620460211367, respectively.

\begin{figure*}[!t]
\centering
\includegraphics[width=0.91\linewidth]{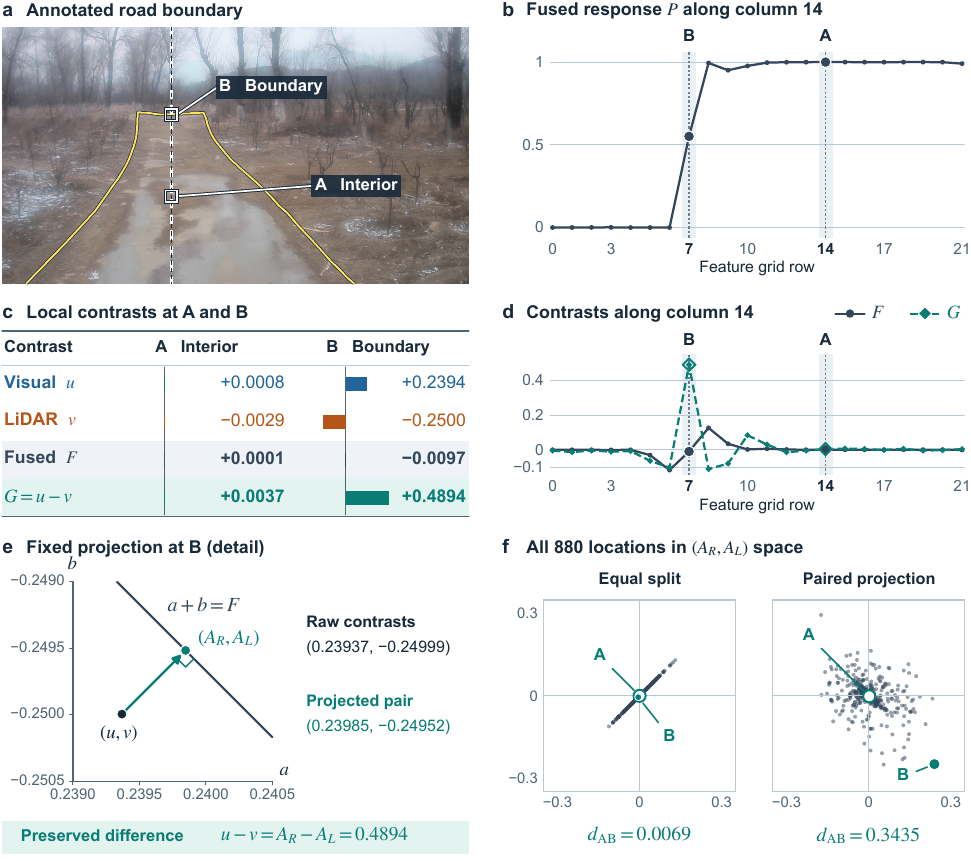}
\caption{Similar fused contrast at two locations with different branch responses on ORAD-3D. (a) Column 14 crosses boundary block B and road-interior block A. (b) The fused response $P$ rises near B. (c,d) Fused contrast $F$ is weak at both blocks, but modality contrast $G$ peaks at B. (e) With fixed projection, the components differ by $u-v$. (f) Splitting $F$ equally places all 880 locations on the diagonal. Retaining $G$ separates A and B in the $(A_R,A_L)$ plane (horizontal and vertical axes, respectively) before normalization.}
\label{fig:pair}
\end{figure*}

We considered interior blocks with at least 512 valid pixels and 10--90\% road coverage. Among those with $|F|<0.01$, the largest $|G|$ occurred at B (row 7, 554 road pixels) in the channel for the bottom-right cell of the lower-left quadrant. Of the blocks in this column with all 1,024 pixels labeled as road, A occupies the lower median row (14). Panels (b) and (d) show all 22 rows without smoothing. The branch contrasts are small at A but large and opposite in sign at B. For this channel pair, the blocks differ by 0.0098 in fused contrast and 0.4857 in modality contrast. Since we selected B for its large modality contrast, this example cannot establish how common the pattern is.

\subsection{Effect of projection before normalization}
Within a complete window $W$, deviations from the window mean sum to zero. Decomposing each $z_i$ into that mean and a deviation gives
\begin{equation}
\sum_{i\in W}z_i(z_i-\bar z_W)=\sum_{i\in W}(z_i-\bar z_W)^2.
\end{equation}
Summing over windows gives the energy identity in the main paper. A constant difference between branch responses contributes nothing to $G$. Conversely, if $G$ vanishes over the entire connected grid, the signed difference must be spatially constant within each channel. The common divisor of six preserves each window's zero sum even at the edges, so $F$ and $G$ have zero spatial mean before and after zero padding.

For each component and quadrant, group normalization (GN) centers $n=8\times24\times40$ entries, including the padded rows. With $\widetilde x=x-\bar x$ and $H=\rho G$, the centered components are $(F\pm\widetilde H)/2$. The GN denominators $s_+=s_R$ and $s_-=s_L$ for $A_R$ and $A_L$ satisfy
\begin{equation}
s_{\pm}^2=\frac{\lVert F\rVert^2+\lVert\widetilde H\rVert^2\pm2\langle F,\widetilde H\rangle}{4n}+10^{-5}.
\end{equation}
Since $F$ has zero mean, $\langle F,\widetilde H\rangle=\langle F,\rho G\rangle$. Centering thus removes any mean induced by spatial variation in $\rho$ while preserving the cross term. Its opposite signs in the two variances make the relative scales sensitive to how the retained contrasts align across locations and channels. For fixed projection, $\widetilde H=G$. The GN denominators for the lower-left quadrant in Fig.~\ref{fig:pair} were 0.04777 and 0.03758.

To isolate the effect of projection before GN, consider three pairs of logits $(r,\ell)=(q,0),(0,q),(q/2,q/2)$ with $F=\mathcal C\sigma(q)\ne0$ in one group. They yield identical fused responses but different modality contrasts, $G=F,-F,0$, respectively. When $F$ and $G$ undergo separate nonaffine GN, the third representation is the midpoint of the first two because GN maps $F$ and $-F$ to opposite outputs. Any fixed affine convolution preserves this midpoint.

For each of the first two inputs, the centered components are $z+h$ and $z-h$ in some order, where $z=F/2$ and $h=\widetilde{\rho z}$ can differ between inputs. Since $z$ is centered, $a=\langle h,z\rangle/\lVert z\rVert^2$ is the mean of $\rho_i$ weighted by $z_i^2$, so $0<a\leq1$. Write $N(y)=y/\sqrt{\lVert y\rVert^2/n+10^{-5}}$ and $\phi(t)=t/\sqrt{t^2\lVert z\rVert^2/n+10^{-5}}$. Cauchy--Schwarz gives $\lVert z\pm h\rVert\geq(1\pm a)\lVert z\rVert$. As $\phi$ is strictly concave on $[0,\infty)$,
\begin{equation}
\frac{\langle N(z+h)+N(z-h),z\rangle}{\lVert z\rVert^2}
\leq\phi(1+a)+\phi(1-a)<2\phi(1).
\end{equation}
For the third input, both centered components equal $z$. The left side of (A3) then equals $2\phi(1)$, strictly above both endpoint values. The normalized components violate the midpoint relation under both fixed and adaptive projection. No fixed affine convolution of separately normalized contrasts can therefore reproduce the normalized pair before channel mixing for every choice of input logits.

\begin{table*}[!t]
\caption{Mean boundary intersection over union (B-IoU) for the five networks in Table~1, evaluated with the same three seeds. Bold values mark the highest mean in each column. CFH-Net* denotes our implementation.\label{tab:interval}}
\centering\footnotesize\renewcommand{\arraystretch}{1.08}\setlength{\tabcolsep}{3pt}
\begin{tabular*}{\textwidth}{@{\extracolsep{\fill}}lrrr@{}}
\toprule
Network & ORAD-3D cross-day (\%) & Finnish winter (\%) & KITTI semantic subset (\%)\\
\midrule
Evi-RoadSeg & 24.322 & 10.595 & 20.038 \\
CSFNet-2 & 23.654 & 8.771 & 11.269 \\
CFH-Net* & 28.221 & 9.802 & 23.397 \\
DINOv3 image-only & 27.541 & 19.845 & 30.417 \\
\midrule
\dsce{} & \textbf{28.895} & \textbf{25.734} & \textbf{32.247} \\
\bottomrule\end{tabular*}
\end{table*}

\section{Training and evaluation}
\setcounter{equation}{0}
\subsection{Inputs and supervision}
We padded each $360\times640$ image by repeating its top row 24 times. The 12 projected light detection and ranging (LiDAR) descriptors encode return presence, density, depth in the camera coordinate system, height, intensity and position. We reprojected the 25th percentile of elevation (scaled by $1/3$) and three class probabilities from a frozen single-frame elevation mapper (softmax temperature 0.1) onto the image grid. In each branch, eight-group GN and a rectified linear unit follow each of the two feature convolutions. At the second stage, the quadrant heads use the branch features before we add $U_1$, and the subregion projections use the resulting sums. Channel scales start at 0.5.

For an ORAD-3D cell with $n^+$ road pixels among $n$ valid pixels, the normalized counts are $y=n^+/64$ and $w=n/64$. Row and column targets are sums of these counts, whereas quadrant targets are averages over four cells. With $p_i=\sigma(z_i)$, the soft Dice loss is
\begin{equation}
\mathcal L_{\rm Dice}=1-\frac{2\sum_i p_i y_i+1}{\sum_i(p_iw_i+y_i)+1}.
\end{equation}
We trained with batches of 16, a weight decay of 0.01 and no data augmentation. After 16 epochs, we kept the model weights, reset the state of Adam with decoupled weight decay (AdamW) and trained for another 14 epochs. In each phase, cosine decay reduced the learning rate to one tenth of its initial value. For heads using frozen DINOv3 features, the two phases began at 0.002 and 0.0008, respectively. Within each fold and seed, all encodings used the same minibatches and initial values for weights common to the models. Tables~1 and S1 use seeds 1701, 2718 and 3141. Tables~2, 3, S2 and S3 add 5772 and 8119.

\subsection{Reference networks and computational cost}
Evi-RoadSeg uses two 18-layer residual networks (ResNet-18) and an evidential loss. CSFNet-2 uses the Short-Term Dense Concatenate backbone (STDC2) with a three-channel geometry input and upsamples features to match each skip connection's resolution. We implemented CFH-Net with two Mix Transformer (MiT-B1) encoders, four rectification and fusion stages and a 128-channel additive decoder. For all three networks, we initialized encoders with ImageNet weights, estimated surface normals from gap-filled depth and camera intrinsics, and averaged output probabilities over $4\times4$ blocks. New layers started at learning rates of 0.001 and 0.0004 in the two phases, with pretrained layers using one tenth of these rates. We trained CSFNet-2 and CFH-Net with cross-entropy weighted by valid pixel counts, using bfloat16 mixed precision for CFH-Net.

At $384\times640$, each multiply--accumulate (MAC) in convolutions, linear layers and matrix products counted as two floating-point operations (FLOPs). We excluded preprocessing, pooling, normalization, reductions and elementwise operations, including the retention coefficient calculation. The DSCE-Net head required 156.303 million MACs with auxiliary predictions. Including the elevation encoder, DSCE-Net used 132,259 more parameters and 0.219 billion more FLOPs than the image-only baseline.

\subsection{Sampling and label conventions}
We assigned the 12 ORAD-3D dates cyclically to three folds in chronological order (588, 532 and 543 held-out frames). Mask values 255, 0 and 128 denote road, background and ignored pixels. Per seed, we trained one model per fold and a fourth on all 1,663 source frames for transfer. We fixed the latter's final weights and used a threshold of 0.5 on all targets. We had access to target scores while designing the network. The transfer comparisons are therefore retrospective.

Each Finnish winter split contains one rural and one suburban sequence, with 400 frames per test sequence and 100 per validation sequence. We treated nonzero mask values as road, pooled counts within each split and averaged the split scores equally. We weighted ORAD-3D dates equally and pooled counts across frames per seed on other transfer sets. All comparisons weighted seeds equally.

On A2D2, we sampled 48 front-center frames per drive across 21 drives on eight dates. For drive length $N$, we used zero-based indices $\lfloor(2j+1)N/96\rfloor$ for $j=0,\ldots,47$. Road labels included normal streets, drivable cobblestone, slow drive areas, speed bumps, zebra crossings, solid and dashed lines, and painted driving instructions. We ignored the ego vehicle, blurred areas, rain dirt, sky and unknown colors and assigned remaining classes to background. We set reflectance to zero and retained the frame with no projected returns.

We evaluated the 289 labeled KITTI Road training images in the image plane. The red channel identifies valid pixels and the blue channel marks road within that region. The separate semantic subset comprised 32 frames from eight drives, including 30 frames from one day. All trajectories remained over 100~m from KITTI Road training locations. We excluded ignored pixels and assigned class 7 to road and the other 18 evaluation classes to background.

For B-IoU, we assigned each cell on the prediction grid its majority reference label. We excluded tied and unlabeled cells from both masks. In each mask, the inner boundary band consists of foreground cells within a Chebyshev distance of two cells from the nearest valid background cell.

\section{Paired comparisons}
\subsection{Network and encoding comparisons across datasets}
\begin{figure*}[!t]
\centering
\includegraphics[width=\linewidth]{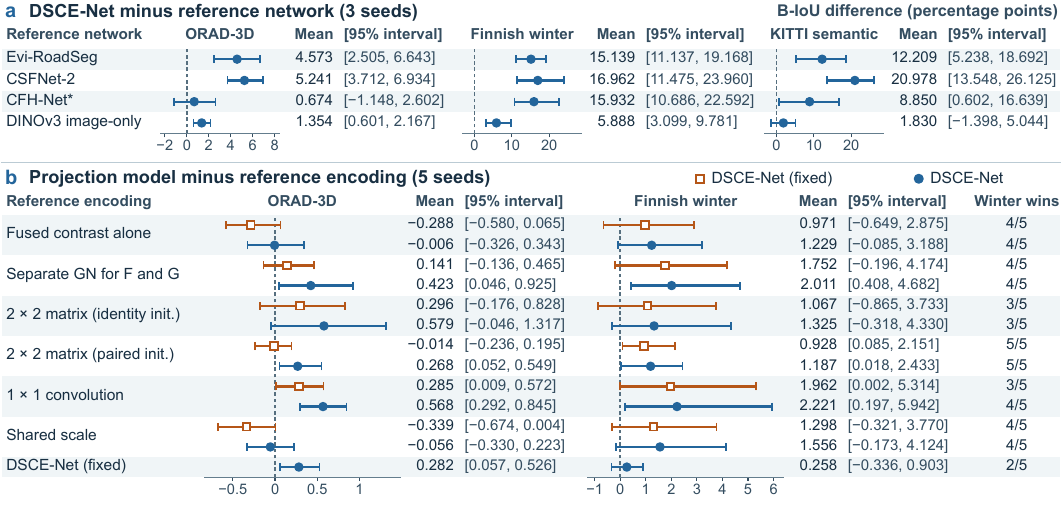}
\caption{Paired B-IoU comparisons. Points show mean differences in percentage points, and bars span the paired 95\% intervals. Positive values favor (a) DSCE-Net over the reference network or (b) the indicated model over the reference encoding. Winter wins count seeds with higher B-IoU than the reference.}
\label{fig:paired}
\end{figure*}

Table~\ref{tab:interval} reports mean B-IoU for the networks in Table~1. To estimate uncertainty in the differences between DSCE-Net and each reference network (Fig.~\ref{fig:paired}a), we held the three seeds fixed and drew 10,000 paired bootstrap samples of ORAD-3D dates, sequences within each winter split or KITTI drives. We used the same draws for all networks and took the 2.5\% and 97.5\% quantiles as interval endpoints.

Tables~2 and 3 in the main paper compare encodings over the same five seeds. Relative to separate GN of $F$ and $G$, DSCE-Net had higher mean B-IoU on A2D2 and the KITTI semantic subset. Road IoU rose on A2D2 but fell by 0.109 percentage points on the subset. On KITTI Road, which differs in scenes and labels, both scores fell and the shared-scale control led on both metrics.

\begin{table}[!t]
\caption{Mean B-IoU for cross-day evaluation on ORAD-3D and transfer to Finnish winter roads. All encodings use both sensors, the same DINOv3 backbone and the five seeds in Table~2. Bold values mark column maxima.\label{tab:seeds}}
\centering\footnotesize\renewcommand{\arraystretch}{1.08}\setlength{\tabcolsep}{3pt}
\begin{tabular*}{\linewidth}{@{\extracolsep{\fill}}lrr@{}}
\toprule
Encoding & ORAD-3D (\%) & Winter (\%)\\
\midrule
Fused contrast alone & 29.163 & 23.703 \\
Separate GN for $F$ and $G$ & 28.734 & 22.922 \\
Trainable $2\times2$ (identity init.) & 28.579 & 23.607 \\
Trainable $2\times2$ (paired init.) & 28.889 & 23.746 \\
Trainable $1\times1$ convolution & 28.590 & 22.712 \\
Shared scale & \textbf{29.214} & 23.376 \\
\midrule
DSCE-Net (fixed) & 28.875 & 24.674 \\
\dsce{} & 29.157 & \textbf{24.932} \\
\bottomrule
\end{tabular*}
\end{table}

\subsection{Projection constraints and variation across seeds}
To allow both the sum and the difference of the outputs to vary during training, we used a trainable $2\times2$ matrix at each stage. We shared it across locations and channel pairs and initialized it to the fixed projection ($\rho=1$) or the identity. A bias-free $64\times64$ pointwise convolution initialized to the identity also allowed mixing across channels. The matrix and convolution add 8 and 8,192 parameters, respectively. The shared-scale control retains the fixed projection and pools its two components within each quadrant, so the cross term cancels in the variance.

Figure~\ref{fig:paired}b shows paired intervals for B-IoU differences between encodings in Table~\ref{tab:seeds}. We held all five seeds fixed and drew 10,000 paired bootstrap samples of the 12 ORAD-3D dates. Winter intervals reflect variation across seeds and the four observed sequences. We jointly resampled five seeds and two sequences per split with replacement, enumerating all $5^5\times2^2\times2^2=50{,}000$ ordered draws. We pooled counts within splits, averaged scores equally across splits and seeds, and used the 2.5\% and 97.5\% quantiles throughout.

We compared both projection models with the network whose trainable matrix started from the fixed projection. On Finnish winter roads, DSCE-Net and its fixed variant achieved higher B-IoU for all five seeds (Fig.~\ref{fig:paired}b). For DSCE-Net, the mean gain was 1.192 points for the first three seeds and 1.179 for the other two. Across all five seeds, the mean gains were 0.82 points in road IoU and 1.19 in B-IoU. With separate GN of $F$ and $G$ as the baseline, the B-IoU gains differed more between the two groups of seeds (1.103 and 3.373 points). The fixed variant ($\rho=1$) served as the reference in the initial five-seed comparison. DSCE-Net learns $\rho$ at both stages from an initial value of 0.9. The interval for the winter B-IoU difference between DSCE-Net and the fixed variant included zero.
\begin{table*}[!t]
\caption{Road IoU and boundary IoU at inference, averaged over five seeds. Within each model, Original gives the scores before intervention. We kept the trained weights fixed and applied each intervention at both stages. Removing $G$ leaves $(F/2,F/2)$ before GN. We computed the spatial mean of $\rho$ per channel over each frame's padded grid.\label{tab:intervene}}
\centering\footnotesize\renewcommand{\arraystretch}{1.08}\setlength{\tabcolsep}{3pt}
\begin{tabular*}{\textwidth}{@{\extracolsep{\fill}}llrrrrrr@{}}
\toprule
& & \multicolumn{2}{c}{ORAD-3D cross-day (\%)} & \multicolumn{2}{c}{Finnish winter (\%)} & \multicolumn{2}{c}{KITTI semantic subset (\%)}\\
\cmidrule(lr){3-4}\cmidrule(lr){5-6}\cmidrule(l){7-8}
Trained model & Inference setting & Road IoU & B-IoU & Road IoU & B-IoU & Road IoU & B-IoU\\
\midrule
DSCE-Net (fixed) & Original & 88.252 & 28.875 & 82.935 & 24.674 & 82.946 & 30.015\\
DSCE-Net (fixed) & Remove $G$ & 86.356 & 24.829 & 82.044 & 22.137 & 80.192 & 23.922\\
DSCE-Net (fixed) & Use a shared scale & 88.173 & 29.005 & 82.794 & 24.903 & 83.229 & 30.148\\
\midrule
DSCE-Net & Original & 88.363 & 29.157 & 83.245 & 24.932 & 84.749 & 32.935\\
DSCE-Net & Spatial mean of $\rho$ & 88.364 & 29.102 & 83.282 & 24.966 & 84.729 & 32.762\\
DSCE-Net & Set $\rho=0.9$ & 88.355 & 29.031 & 83.308 & 24.990 & 84.700 & 32.549\\
DSCE-Net & Set $\rho=1$ & 88.379 & 29.120 & 83.284 & 24.971 & 84.729 & 32.712\\
\bottomrule\end{tabular*}
\end{table*}

\section{Modality contrast at road boundaries}
\setcounter{equation}{0}
\subsection{Stratifying boundary errors by local cancellation}
Unequal branch contrasts $u,v$ can have the same or opposite signs. Figure~5 examines how boundary errors vary with the extent to which opposing contrasts cancel in their sum. We defined common strata for all five seeds by pooling first-stage contrasts from three encodings (fused contrast alone, separate GN for $F$ and $G$, and fixed projection) over the first three seeds. With 32 channel pairs per encoding and seed, each sum covers 288 pairs per block,
\begin{equation}
\kappa=\frac{\sum_c(|u_c|+|v_c|-|u_c+v_c|)}
{\sum_c(|u_c|+|v_c|)+10^{-12}}.
\end{equation}
The index measures cancellation in $u+v$. Because fusion applies the sigmoid after adding the logits, this sum generally differs from $F$. Even in the highest stratum, fused contrast need not be weak. The index determines neither the magnitudes of $F$ and $G$ nor the group inner product in (A2). We used the tertiles of 1,463,440 out-of-fold source blocks to set common cutoffs of 0.069417 and 0.202353 without labels. Each $4\times4$ block of output cells kept the same assignment across comparisons. The first two valid rows lie outside the contrast grid and contribute to the overall scores but not to stratification.

We counted pixel errors at native resolution on both sides of the annotated boundary. The winter boundary band covered 7.34\% of pixels and comprised cells whose $5\times5$ neighborhood contained both road-majority and background-majority cells. Before inspecting adaptive predictions, we chose the Fig.~4 crops from disagreements among the image-only baseline, separate GN for $F$ and $G$, and fixed projection (seed 1701).

\subsection{Error distribution and score ranking}
We compared two networks trained with fixed projection and different GN groupings. In the winter boundary band, normalizing the projected components separately reduced class-balanced error relative to a shared scale by 0.485, 0.873 and 1.160 percentage points from low to high cancellation. The reduction was 0.675 points greater at high than at low cancellation (joint resampling interval $[0.079,0.994]$). In the high-cancellation stratum (36.21\% of the band), the false positive rate fell by 5.05 points and the false negative rate rose by 2.73. We also compared fixed projection with separate GN of $F$ and $G$. Subtracting the pixel error rate of fixed projection from that of this baseline gave $-0.037$, $0.022$ and $0.161$ points on ORAD-3D and $-0.157$, $-0.803$ and $-0.747$ on the KITTI semantic subset, from low to high cancellation.

We assessed how well fixed projection and separate GN of $F$ and $G$ distinguished road from background across thresholds. Within each sequence, we ranked road scores over the full winter boundary band and weighted cells by their road and background pixel counts. Ties received half credit for the area under the receiver operating characteristic curve (AUROC). For average precision (AP), we weighted precision by the recall increment at each distinct score. Averaged equally over four sequences and five seeds, AUROC and AP were 77.143\% and 73.046\% with fixed projection and 76.209\% and 71.802\% with separate GN of the two contrasts. Both metrics favored fixed projection on all four sequences after averaging over seeds. These comparisons use separately trained networks. The interventions in Table~\ref{tab:intervene} change the inference procedure while keeping the trained weights fixed.

\end{document}